\documentclass[letterpaper]{article} 
\usepackage{aaai2027}  
\usepackage[hyphens]{url}  
\usepackage{graphicx} 
\usepackage{natbib}  
\usepackage{caption} 
\usepackage{algorithm}
\usepackage{algorithmic}
\usepackage{multirow}
\usepackage{newfloat}
\usepackage{listings}
\DeclareCaptionStyle{ruled}{labelfont=normalfont,labelsep=colon,strut=off} 
\floatstyle{ruled}
\newfloat{listing}{tb}{lst}{}
\floatname{listing}{Listing}

\usepackage{booktabs}

\title{Does Answer Correctness Mean Knowledge Mastery? \\ LLMs-Assisted Code Annotation for Knowledge Diagnosis}
\author{
	Zhizezhang Gao\textsuperscript{\rm 1}
	Jiaqi Liu\textsuperscript{\rm 1},
	Shiming Chen\textsuperscript{\rm 1},
	Yingzhi Zhang\textsuperscript{\rm 1},
	Mohammed Saqr\textsuperscript{\rm 2},
	Ahmed Tlili\textsuperscript{\rm 3},
	Jun Feng\textsuperscript{\rm 1}\corresponding
}
\affiliations{
	\textsuperscript{\rm 1}Northwest University, Xi'an, China\\
	
	\textsuperscript{\rm 2} University of Eastern Finland, Joensuu, Finland\\
	\textsuperscript{\rm 3} Beijing Normal University, Beijing, China\\
}

\begin{document}

\maketitle

\begin{abstract}
Online judge systems (OJS) are efficient at verifying the functional correctness of student programs (i.e., whether they pass all test cases), but they often fall short in evaluating whether students have truly mastered the intended underlying knowledge. It is not uncommon for students to ``fool'' the system by using hard-coded answers or workaround strategies. Although instructors can manually identify such cases, the effort becomes unsustainable at scale due to the overwhelming volume of submissions. To address this challenge, we propose an automated knowledge annotation framework powered by large language models (LLMs) to annotate 43907 functionally correct submissions collected from 380 programming tasks. The framework follows a two-phase, dual-role process: LLMs first act as a teacher to assess whether each code submission demonstrates the targeted knowledge, and then as a reviewer to validate annotation consistency and, if necessary, trigger re-annotation. Experimental results, including manual inspection and fine-grained analysis of 289 accepted solutions from three representative tasks, confirm a widespread discrepancy between answer correctness and knowledge mastery: only 38.4\% of the accepted solutions fully reflected the target knowledge. The structured annotation reports generated by our framework can help instructors identify group-level conceptual blind spots and detect frequent avoidance strategies, informing task redesign and improving alignment between instructional intent and task execution. Moreover, this approach contributes toward building a dual-dimensional evaluation paradigm in OJS, assessing both functional correctness and knowledge mastery, and offers a scalable tool for fine-grained diagnostic feedback in large-scale programming education. Our code and dataset are publicly available.
\end{abstract}

\begin{links}
	\link{Code and Datasets}{https://github.com/pk456/code_mas.git}
\end{links}


\section{Introduction}
Online Judge Systems (OJS) have been widely adopted in programming education to support automated assessment of students' code by verifying its functional correctness against a predefined set of test cases. Once a submission produces the expected output for all test cases, it is marked as ``Accepted'' (AC); otherwise, it is rejected with an error status (e.g., Wrong Answer, Runtime Error, or Time Limit Exceeded) to indicate that the solution has not satisfied the evaluation criteria \cite{liu2023judges}. However, these traditional systems primarily focus on output accuracy, offering limited insight into whether students' source code genuinely reflect the intended learning objectives or the targeted programming knowledge and skills \cite{wasik2018survey}. This functionality-oriented evaluation mechanism can be easily circumvented: students may employ hard-coded outputs, avoid key knowledge, or use alternative structures to solve problems without demonstrating actual understanding. While instructors are capable of identifying such behaviors, manual review is infeasible at scale and rarely sustainable in instruction \cite{ostlund2023s}. Consequently, teachers may struggle to accurately gauge students' conceptual understanding, detect learning bottlenecks, or provide timely and targeted interventions, ultimately reducing pedagogical effectiveness of formative assessments \cite{qian2017students}.

Recent advances in Large Language Models (LLMs) have demonstrated strong performance in problem-level knowledge annotation, benefiting from their natural language understanding and generation capabilities \cite{moore2024automated, li2025knowledge}. This suggests great potential for leveraging LLMs in structured programming education contexts. However, current research primarily targets problem-side annotation and rarely considers student-side code artifacts \cite{sun2023wse}. Although LLMs have shown promise in supporting tasks such as error detection, feedback generation, and recommendation, most applications remain focused on incorrect code, offering limited insight into how well correct code aligns with instructional goals \cite{hellas2023exploring, nguyen2024using}.

Motivated by these, we propose a LLMs-assisted code knowledge annotation framework, aimed at evaluating whether students' correct submissions authentically embody target knowledge. The framework adopts a two-stage pipeline: firstly, LLMs acts as virtual instructor, evaluating the presence or absence of knowledge in student code based on problem objectives. Then, LLMs transitions to reviewer role, verifying the internal consistency and logic of annotations, and triggering re-annotation when necessary. This framework operates without human supervision and supports generation of structured knowledge diagnosis reports. To validate this framework, the present study relies on both large-scale experiments and small-sample manual inspections with fine-grained analysis. Specifically, this study addresses the following research questions (RQ):

\begin{itemize}
	\item \textbf{{RQ1:}} To what extent does functional correctness reflect students' mastery of targeted programming knowledge?
	\item \textbf{{RQ2:}} Can LLMs automatically and reliably annotate whether functionally correct code genuinely demonstrates the targeted programming knowledge?
	\item \textbf{{RQ3:}} What instructional insights can knowledge annotation of code provide for programming education?
\end{itemize}

\section{Related Work}
\subsection{Knowledge Annotation}
The challenge of knowledge annotation lies in establishing meaningful links between domain concepts and either the text of problems or student's solution \cite{li2024automate}. Early work employed recurrent neural network to learn local semantic embeddings of problems, achieving binary classification of concept labels \cite{sun2018automatic}. To address more complex educational scenarios, researchers have augmented models with multimodal and domain‑specific information to improve annotation accuracy, such as knowledge‐graph embeddings in math problems \cite{huang2020neural} and semantic–knowledge mapping network in physics question \cite{wang2023s}. 

Recently, the powerful generative and inferential capabilities of LLMs have led to new approaches in annotation research \cite{huang2023pqsct}. Li et al. explored LLMs as knowledge annotators, combining Chain‑of‑Thought (CoT) prompting with in‑context learning to emulate expert‐level concept reasoning \cite{li2024automate}. Notably, they extended LLMs with multi‑agent framework, orchestrating specialized agents to decompose complex concept definitions into subtasks and thereby efficiently annotate knowledge in math exercises \cite{li2025knowledge}.

Despite these advances in problem annotation, there remains few research works to consider automatic knowledge annotation of student code submission. Existing approaches focus primarily on problem‐level labeling and thus fail to capture the individual differences and strategic diversity evident in students' actual programming processes. Moreover, the hierarchical structure of code and the complexity of semantic implementation pose higher demands on concept modeling \cite{li2022pst}. Therefore, there is a need for a code‑centric annotation methodology that supports multi‑level structural recognition and semantic attribution, thereby enhancing the granularity and effectiveness of assessment in programming education.

\subsection{LLMs in Programming Feedback}
LLMs have attracted widespread attention for providing programming feedback \cite{prather2023robots}. Hellas et al. found that LLMs can effectively identify common mistakes and deliver timely feedback, especially for syntax and logic errors \cite{hellas2023exploring}. MacNeil et al. further demonstrated the strengths of LLMs in error detection and targeted suggestions during code repair \cite{macneil2024decoding}. Nguyen found GPT-4 could adapt its responses to each student's code, helping learners gain deeper understanding as they work through programming challenges \cite{nguyen2024using}. However, most research mainly focused on feedback for incorrect code which does help students solve problems, and paid less attention to analyzing correct submissions which could help assess whether the knowledge and skills are truly mastered. 

\section{Method}

\subsection{Context}
This study was conducted in the context of an introductory programming course (CS1) using C language offered at a public university from 2020 to 2023. The research protocol was reviewed and approved by the university's Ethical Review Board. The course, is designed for students majoring in computer science and related disciplines without requiring programming experience. The curriculum introduces foundational knowledge and skills, covering key topics, from input/output operations to pointer. To assess students' mastery of content, formative assessments and final exam are embedded as core components of the instructional design, which require students to online complete programming tasks. 

To support the generation of formative assessments and final exam, facilitate automated evaluation with immediate feedback, and enable plagiarism detection and remote proctoring, the course uniformly adopted the Programming Teaching Assistant (PTA) platform, one of the most feature-rich OJS \cite{quadir2023arcs, gao2022gender, gao2025tracing}. During problem-solving activities, students submit their code to PTA, and it returns instant feedback. A submission is marked as AC when it passes all predefined test cases, indicating functionally correct output. In fact, traditional OJS like PTA evaluate only the external correctness of a program \cite{liu2023judges}: whether it produces the expected output, while disregarding aspects of internal quality. Consequently, students may obtain AC through hardcoded solutions, shortcuts, or by circumventing key learning objectives. This phenomenon of functionally correct but pedagogically suboptimal code is a central focus of our study.

\begin{figure*}[!ht]
	\centering
	\includegraphics[width=\linewidth]{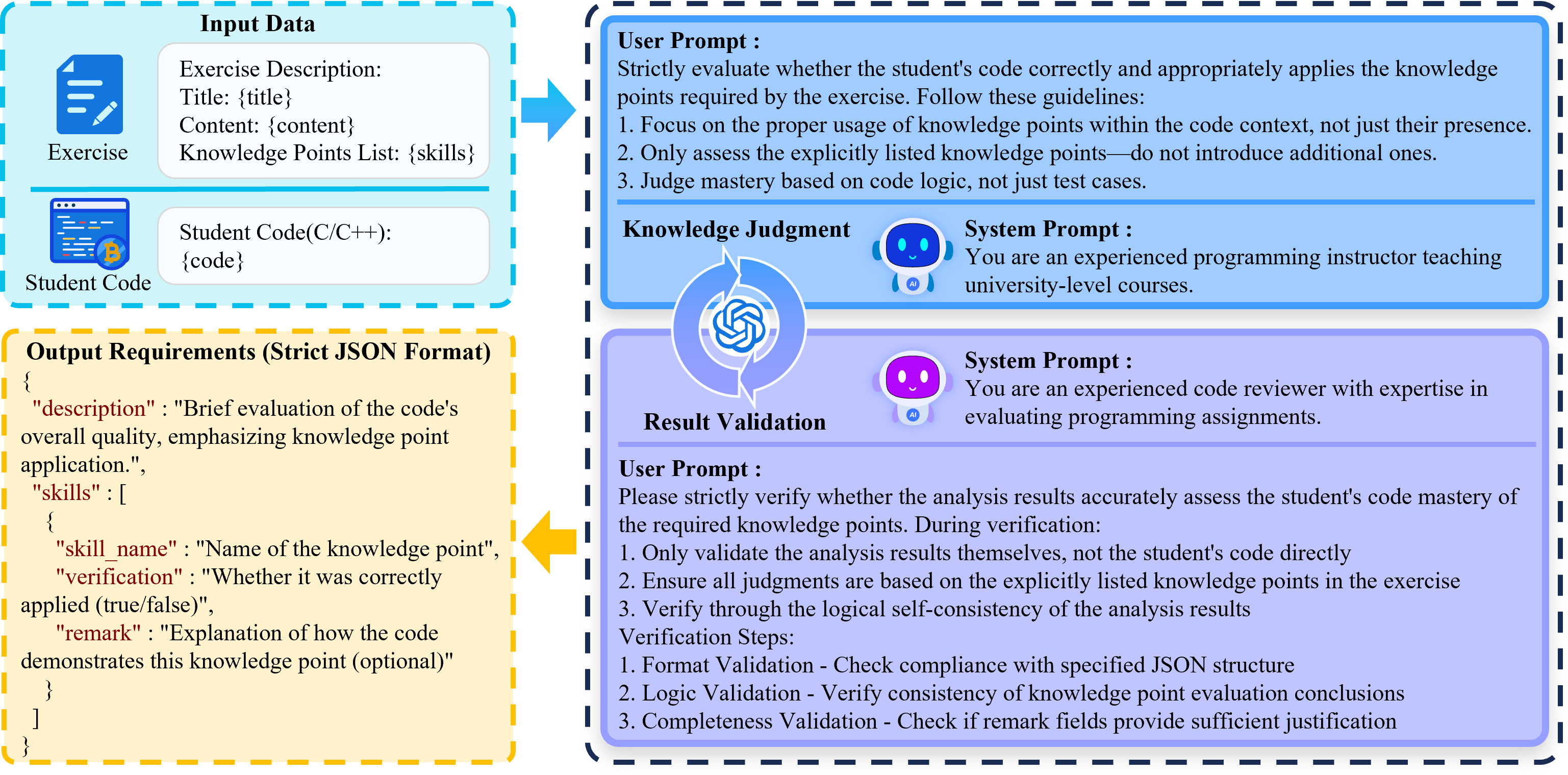}
	\caption{Two-phase code annotation workflow based on LLMs.}
	\label{workflow}
\end{figure*}

\subsection{Dataset}
To systematically analyze the representation of key knowledge in functionally correct code, this study collected a dataset comprising 43907 functionally correct code submissions from 380 programming problems in the course from 2020 to 2023. Other 11261 code submissions that were non-executable or produced incorrect outputs were excluded from the analysis as they were unrelated to the study's objectives. Here, code refers exclusively to each student's final submission for each problem, with intermediate iterations omitted to reduce workload. Experiments were conducted on this dataset. Furthermore, we extract two representative categories of programming issues from formative assessments to construct an analysis dataset, namely: hard-coding issue and knowledge avoidance issue, for manual validation and fine-grained analysis. In total, three problems containing 289 accepted code submissions were included, each previously annotated by authors to identify the targeted knowledge and ensure clear instructional intent.

\subsubsection{Hard-coding}
The core characteristic of this issue is the presence of ``shortcut'' solutions. Specifically, they may embed specific values or logic into the code, directly outputting known fixed results or implementing special-case logic for a small set of specific inputs, thereby achieving an AC result. This approach circumvents the fundamental algorithms and structures that the problem is designed to assess. AC submissions for such problems often exhibit a strong degree of differentiation: some with comprehensive program design, while others with hard-coding.

\begin{itemize}
	\item \textbf{Example Problem ($P_{1}$):} Find all prime numbers $\leq$ 100. \\
	\textbf{Problem Descriptions:} Output all prime numbers $\leq$ 100, displaying 10 primes per line. Each output should occupy at least 6 character spaces. \\
	\textbf{Annotated Knowledge:} ($K_{11}$) Nested Loops; ($K_{12}$) Arithmetic Operators and Expressions; ($K_{13}$) Formatted Output Statements.
\end{itemize}

\subsubsection{Knowledge Avoidance}
Many programming tasks require students to utilize specific language features or data structures to implement solutions. However, students may, based on prior experience, choose to use more familiar but less appropriate approaches which do not align with learning objectives. Thus, they may circumvent actual practice of new knowledge.

\begin{itemize}
	\item \textbf{Example Problem ($P_{2}$):} String concatenation. \\
	\textbf{Problem Descriptions:} The task requires students to implement the concatenation of two strings using a ``pointer-based'' approach, explicitly prohibiting use of function \emph{strcat}. \\
	\textbf{Annotated Knowledge:} ($K_{21}$) Pointer-based Representation of Strings; ($K_{22}$) String Input/Output.
\end{itemize}


\begin{itemize}
	\item \textbf{Example Problem ($P_{3}$):} Role swapping using pointers. \\
	\textbf{Problem Descriptions:} The task requires students to input two integers and use pointers as function parameters to implement the swapping of variable values. The function interface provided is \emph{void Swap(int *x, int *y)}. \\
	\textbf{Annotated Knowledge:} ($K_{31}$) Pointers as Function Parameters; ($K_{32}$) Pointer Variable Definition and Dereferencing.
\end{itemize}


\subsection{LLMs-Assisted Knowledge Annotation of Student Code}
To achieve automated accurate and robust knowledge annotation of student code, we design a LLMs-assisted code annotation framework, which is divided into two phases as shown in Figure \ref{workflow}.

In the first phase, LLMs are configured as an experienced programming instructor, using unified prompt template to assess whether AC code correctly reflects target knowledge. The model's output is structured in a \emph{JSON} format, clearly indicating the annotation result (true or false) for each knowledge, along with an explanation (remark). The focus of this phase is to guide the model in making judgments based on teaching objectives, rather than syntactical representation, emphasizing the ``correct application'' of examined knowledge rather than their mere ``presence''.

\begin{figure*}[]
	\centering
	\includegraphics[width=\linewidth]{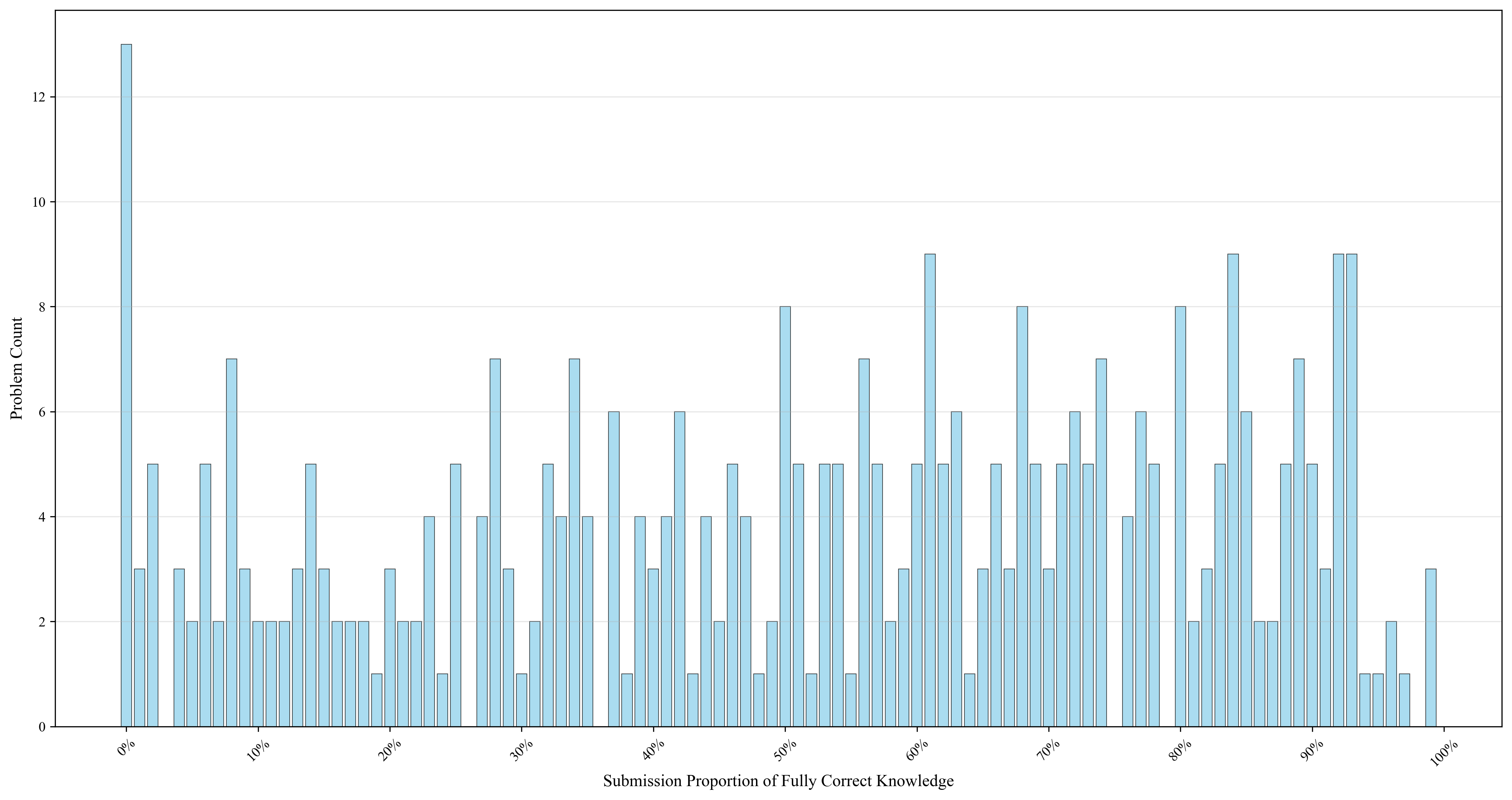}
	\caption{Submission proportion of fully correct knowledge in whole 380 programming problems}
	\label{correct}
\end{figure*}

To further improve the quality of output, the second phase introduces an automated validation mechanism. In this phase, the LLMs independently reviews its outputs from the first phase. This process draws on the recent trend of LLM-as-a-Judge, leveraging the LLM's own evaluation capabilities to assess the quality of generated content \cite{zheng2023judging}. Specifically, the model, acting as a ``code reviewer'', performs checks on structural consistency, the reasonableness of knowledge annotations, and the accuracy of explanations. If any misjudgment or logical inconsistency is detected in the annotations, LLMs returns a ``fail'' status with an error description, prompting previous models to initiate a re-annotation process.

By adopting ``annotation-validation-re-annotation'' workflow, LLMs could effectively reduce the likelihood of misjudgments and drift that may occur in a single model output, enhancing the coherence and robustness of the annotation process \cite{zheng2023judging, yu2024fight}. To validate the accuracy of proposed framework, authors of this study manually cross-checked all 289 code submissions.

\subsection{Tools and Settings}
In our implementation, we utilized DeepSeek-V3, a LLMs developed by DeepSeek-AI. The model was configured with a temperature setting of 0.6 to balance output determinism and diversity, ensuring both consistency in knowledge detection and flexibility in handling varied styles of code and problems.

\section{Results and Discussions}

\subsection{Overview of Results}

\begin{figure}[]
	\centering
	\includegraphics[width=\linewidth]{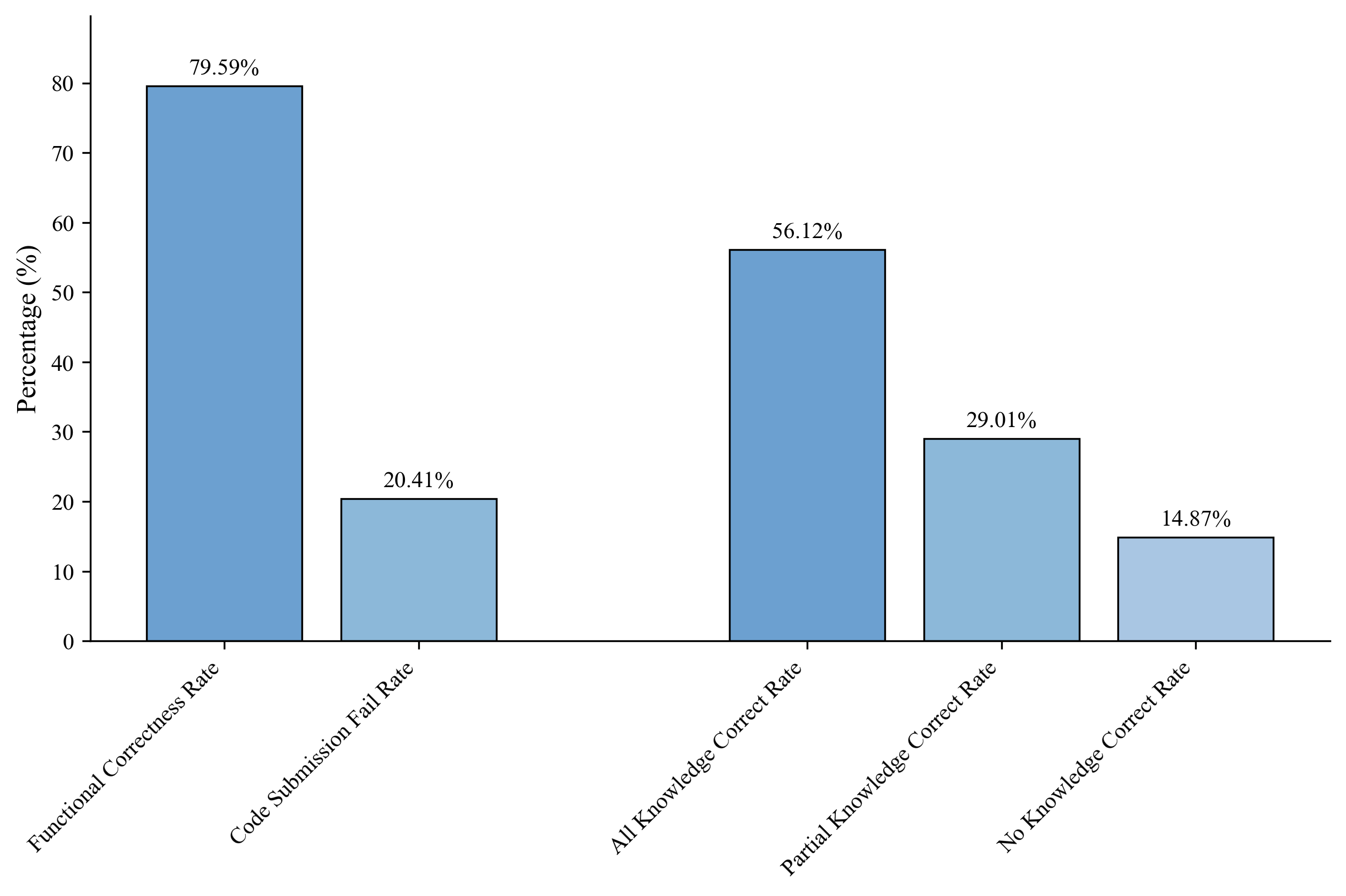}
	\caption{Overall annotation results.}
	\label{overall}
\end{figure}

After LLMs-assisted knowledge-level annotation, Figure \ref{correct} shows the number of programming problems (out of all 380 problems) at different proportions of submissions in which all targeted knowledge points are correctly demonstrated. For example, 13 tasks have a proportion of 0\%, meaning that none of the submissions for these 13 tasks exhibited all knowledge points correctly, even though many of them may have been functionally correct. Notably, the distribution appears fairly uniform across the entire proportion range. Furthermore, Figure \ref{overall} presents an overview of the large-scale annotation results: among all submissions, 79.59\% are functionally correct, yet within these correct solutions, only about half (56.12\%) fully demonstrate all knowledge points. The remaining submissions are either partially correct (29.01\%) or completely incorrect (14.87\%) with respect to the targeted knowledge points. Taken together, these two figures highlight a prevalent phenomenon: ``correct answers $\neq$ conceptual understanding'' \citep{tao2024beyond}.

\subsection{Fine-Grained Analysis}
Selecting 289 AC code submissions across three representative programming problems, we manually evaluated whether the student code demonstrated the target knowledge specified in the problem design or requirement. All authors independently reviewed and cross-validated all annotations and remarks, confirming the correctness of all LLM-generated outputs. This indicates that, at least for the selected analysis dataset, LLMs effectively accomplished the code annotation task and can serve as a substitute for manual inspection. It is worth noting that the review process was far from trivial and spanned an entire month, as it required first understanding the problem statements, then comprehending the methods and strategies used in the students' code, and finally locating the required knowledge points within the code and determining whether they were correctly demonstrated. Finally, we also calculated both knowledge-wise (each knowledge) accuracy rate and all knowledge accuracy for each problem. A summary of the results is presented in Table \ref{result}.

\begin{table}[]
	\caption{Target knowledge representation in accepted code.}
	\label{result}
	\resizebox{\linewidth}{!}{
		\renewcommand\arraystretch{1.3}
		\begin{tabular}{cccc}
			\hline
			Problem                                               & \begin{tabular}[c]{c}Number of \\ AC Code\end{tabular}    & \begin{tabular}[c]{c}Accuracy of \\ Knowledge(\%)\end{tabular}                          &  \begin{tabular}[c]{c}All Knowledge \\ Accuracy(\%)\end{tabular} \\
			\hline
			\multirow{3}{*}{$P_{1}$} & \multirow{3}{*}{90}  & $K_{11}$: 54.4                                  & \multirow{3}{*}{53.3}      \\
			&                      & $K_{12}$: 62.2         &                            \\
			&                      & $K_{13}$: 92.2                   &                            \\
			\hline
			\multirow{2}{*}{$P_{2}$}                 & \multirow{2}{*}{147} & $K_{21}$: 21.8       & \multirow{2}{*}{19.0}      \\
			&                      & $K_{22}$: 95.9                           &                            \\
			\hline
			\multirow{2}{*}{$P_{3}$}         & \multirow{2}{*}{52}  & $K_{31}$: 69.2              & \multirow{2}{*}{67.3}      \\
			&                      & $K_{32}$: 88.5 &       \\ 
			\hline  
			\multicolumn{4}{l} {The all knowledge accuracy of all 3 problems are 38.4\%.}                 
		\end{tabular}
		
	}
\end{table}

Although all these code passed the OJS evaluations and received an AC status-granting students full score-the analysis revealed a notable gap between answer correctness and knowledge mastery. Overall, only 38.4\% of AC code demonstrated complete coverage of the target knowledge, and this discrepancy was particularly significant across different problems.

Specifically, in problem $P_{1}$, the ideal solution involved using nested loops to iterate through each number and determine its primality. However, LLMs-assisted annotation results revealed that only 54.4\% of submissions implemented nested loops, while nearly half of the students resorted to hardcoded outputs (e.g., printing a pre-defined list of prime numbers) or employed basic enumeration strategies. Although these approaches passed the OJ evaluation and received AC status, they did not reflect engagement with the algorithmic thinking targeted by the problem. In String Concatenation problem, the description explicitly required the use of pointer operations for concatenating strings. Yet only 21.8\% of submissions correctly demonstrated the use of string pointers. Most students relied on character arrays with index-based manipulation, or simply printed two strings consecutively to simulate concatenation, thus bypassing pointer arithmetic and address-level operations entirely. As a result, this problem exhibited the lowest overall knowledge coverage, with only 19.0\% of submissions reflecting all learning objectives. In contrast, Role Swap problem yielded relatively stronger performance. Due to its design constraints, which enforced the use of pointers as function parameters, 69.2\% of submissions correctly implemented the intended pointer-passing mechanism, leading to an overall knowledge correctness rate of 67.3\%. Nevertheless, some students adopted workaround strategies: although they syntactically defined the function interface, they performed variable swapping using temporary variables in the main function or simply reversed the output order, thus mimicking pointer usage without truly engaging with the underlying logic of reference-based operations.

\subsection{Case Studies}
\begin{figure}[!ht]
	\centering
	\includegraphics[width=\linewidth]{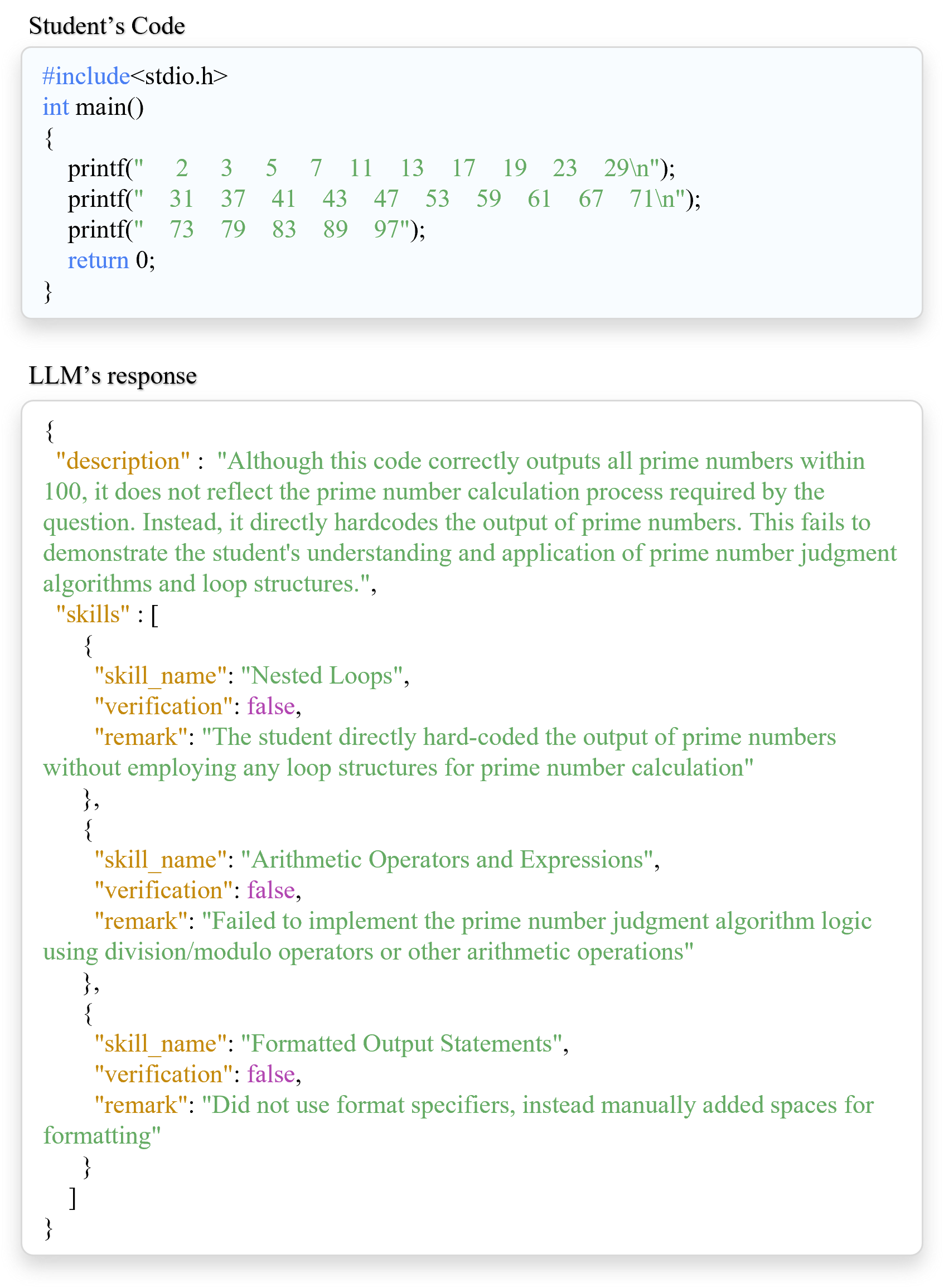}
	\caption{An example of student code and annotation results of problem 1.}
	\label{case1}
\end{figure}
Figure \ref{case1} illustrates an example in $P_{1}$. From a functional perspective, the code fully met the problem requirements and was accepted by OJS. However, from instructional standpoint, the student simply printed a hardcoded list of prime numbers, without implementing any underlying algorithmic logic or structural constructs. LLMs correctly identified that, despite the functional correctness, none of the three target knowledge were reflected in the code. Notably, although ``printf'' statements were present, the model was able to distinguish their use for hardcoded string output from instructional goal of demonstrating formatted outputs, and therefore labeled the knowledge as false. This case illustrates a common pattern: when students are familiar with the expected output or task format, they often employ shortcut strategies to produce correct results, rather than constructing a proper algorithmic solution \cite{liu2023judges}. Such strategic completion is difficult for traditional OJS to detect and is easily misinterpreted as evidence of strong understanding. In contrast, LLMs demonstrated an ability to discern the knowledge implementation path behind the code, offering more instructionally meaningful feedback--namely, whether the student truly engaged with and demonstrated the core learning objectives of the problem.

\begin{figure}[!ht]
	\centering
	\includegraphics[width=\linewidth]{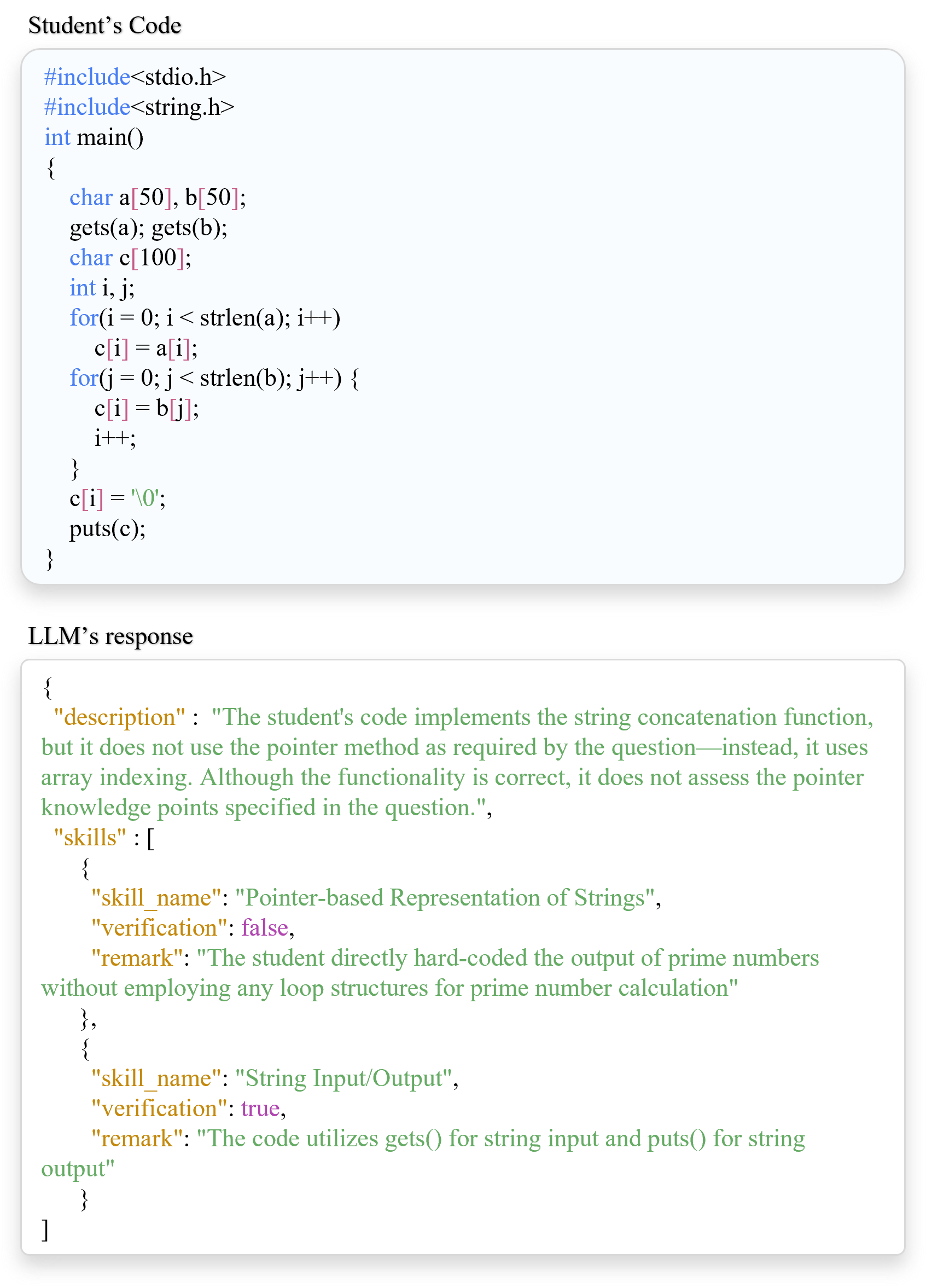}
	\caption{An example of student code and annotation results of problem 2.}
	\label{case2}
\end{figure}

As shown in Figure \ref{case2}, the student's code performs string concatenation by iterating over characters via array indexing. The logic is complete and functionally correct, leading OJS to assign AC. However, from an instructional standpoint, this implementation fails to reflect the expected use of pointers as specified in the problem prompt. Annotation results indicated that while the student successfully performed string input and output, the target knowledge of ``Pointer-based Representation of Strings'' was not demonstrated, as it relied solely on array subscripting rather than pointer-based access. This case highlights a broader issue: when specific learning goals are not explicitly encoded into the evaluation logic, students tend to default to more familiar and lower-cognitive-load strategies, even if that means bypassing opportunities to apply newly introduced knowledge \cite{harilal2024optimising}. Through structural analysis of implementation methods, LLMs was able to identify this common mismatch between functional correctness and pedagogical expectations \cite{tao2024beyond}.

\begin{figure}[!ht]
	\centering
	\includegraphics[width=\linewidth]{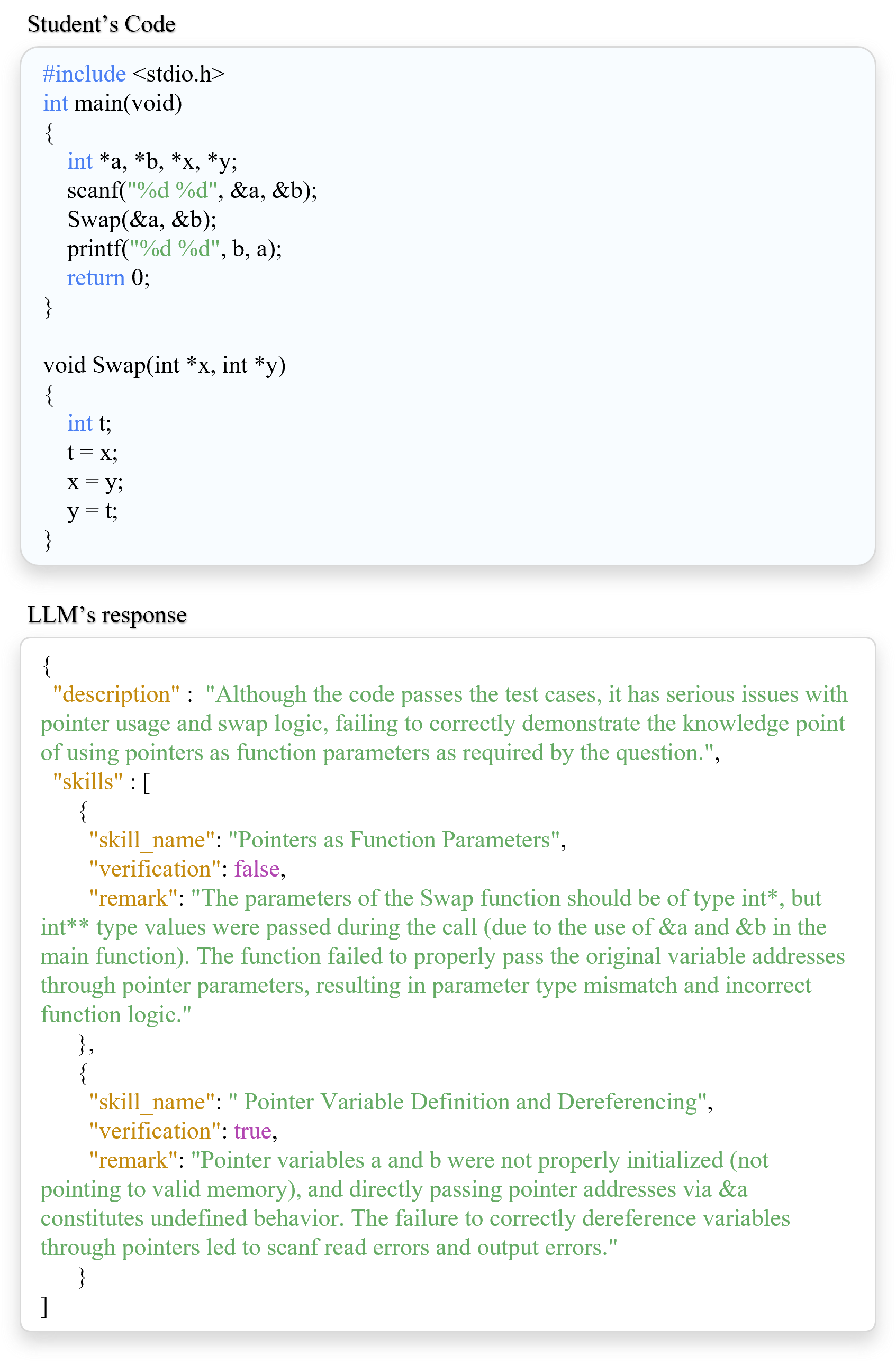}
	\caption{An example of student code and annotation results of problem 3.}
	\label{case3}
\end{figure}

Figure \ref{case3} demonstrated that, although the program compiled and produced correct output, it exhibited serious conceptual flaws in pointer usage. The student declared pointer variables \emph{a} and \emph{b} without initializing them, leaving them unassigned to valid memory. They then passed the addresses of a and b (i.e., double pointers) into the \emph{Swap} function, where the implementation merely exchanged the pointer variables themselves rather than the values stored at those addresses. Inside the \emph{Swap} function, the pointers themselves were swapped, but no dereferencing was performed using \emph{*x} or \emph{*y}, and thus no actual value exchange occurred. This example illustrated a common issue in novice submissions: superficial mimicry of instructor-provided function signatures \cite{zander2020copying}. Although students retained the required interface and attempted to use the address-of operator (\emph{\&}) in the main function, their misunderstanding of pointers led to multiple semantic errors, including: (1) using uninitialized pointers to receive input; (2) passing second-level pointers instead of integer addresses; and (3) failing to dereference and assign values within the \emph{Swap} function. LLMs not only identified these layered semantic issues, but also provided pedagogically meaningful explanations of why such an implementation fails to reflect the intended learning objective \cite{zhan2025coderagent}. This diagnosis offers instructors deeper insight: the student not only lacked mastery of basic pointer operations, but also demonstrated fundamental misconceptions about the relationship between pointer variables, addresses, and values--masked beneath surface-level structural conformity.

\subsection{Implications}
\subsubsection{Students}
Structured annotations on code extend beyond simple ``Accepted'' or ``Wrong Answer'' verdicts to provide students with precise diagnostic feedback \cite{messer2024automated}. By pinpointing exactly which knowledge points have been mastered and which remain elusive, these annotations illuminate the gap between their chosen implementation paths and the underlying conceptual requirements. Students can then target remediation efforts at the specific knowledge they misunderstand, rather than reworking the entire problem, thereby accelerating their learning. Crucially, this approach may help shift student focus from merely ``answering the problem correctly'' or ``passing the exam'' to cultivating algorithmic generality and robustness, which is the true goal of programming learning and competency development \cite{sun2023wse, gao2025towards}. Such a mindset is essential for real-world programming, where unseen inputs and evolving requirements render hard‑coded shortcuts and avoidance strategies untenable.
\subsubsection{Teachers}
No manual code review is necessary, LLMs-assisted annotations deliver fine‑grained diagnostic insights into student' mastery of individual knowledge. By examining aggregate statistics alongside illustrative examples, instructors can swiftly identify class‑wide deviations in knowledge mastery. Concepts that pose widespread cognitive or application hurdles can be flagged early, allowing teachers to adjust lesson plans and deploy targeted interventions in a timely manner, such as targeted mini‑lectures or in‑class exercises \cite{oeztuerk2017data}. Moreover, this feedback loop can drive the iterative refinement of the programming tasks themselves. When the system repeatedly reports that a given problem fails to elicit the intended knowledge point, or is frequently circumvented, educators can revisit the problem's conceptual scope and the expected solution paths, and strengthen the prompts and test specifications. Such adjustments help ensure better alignment between pedagogical objectives and student execution, as an ability to ``reverse‑engineer'' instructional design from authentic student performance.
\subsubsection{Online Judge Systems (OJS)}
This study enables question‑level analysis and annotation of student code by knowledge points, overcoming the limitation of traditional OJS that evaluate solely on functional correctness. By systematically characterizing both the correctness and conceptual fidelity of each submission, it could establish a two‑dimensional scoring paradigm within the OJS: one axis measures functional execution, and the other quantifies knowledge mastery. Integrating code viability with alignment to pedagogical objectives provides a unified evaluation framework that not only enhances the instructional focus of assessments but also lays the technical foundation for stage‑wise learning diagnostics and formative evaluation \cite{liu2023judges}.
\subsubsection{Downstream Tasks}
Our framework produces structured annotations in knowledge level that are both generalizable and scalable, serving as a plug‑and‑play feature set for downstream data‑driven educational application, such as student profiling, automated feedback generation, and adaptive tutoring systems, without requiring any additional preprocessing or manual tagging. Furthermore, this framework can be used to assemble large‑scale programming education datasets with standardized fine‑grained knowledge labels, moving beyond simple binary correctness judgments to nuanced measures of knowledge mastery \cite{li2022pst}. Such richly annotated corpora can deeply power student‑modeling research, such as knowledge tracing and cognitive diagnosis, by providing detailed knowledge‑wise code submission trajectories that enhance efficiency of feature extraction and accuracy of predictive models \cite{duan2025automated}.

\subsection{Limitations}
This study is not without limitations. First, the annotation process is computationally expensive, consuming approximately 15000 tokens per code on average. Future work will need to refine the prompting framework or adopt more efficient LLMs to  reduce computational cost. Second, the current framework focuses exclusively on functionally correct code and does not evaluate knowledge annotation on incorrect submissions. However, this capability is essential for realizing a fully dual-dimensional assessment paradigm that integrates both correctness and knowledge mastery. Finally, the study was conducted on only three representative programming tasks. While they span multiple knowledge areas, the limited coverage may overstate the generalizability of our findings. Broader experimentation across diverse tasks and contexts is necessary to validate and extend the framework's applicability.

\section{Conclusions}
In this study, we design an automated LLMs-assisted knowledge annotation framework to assess whether students' accepted code submission demonstrate target knowledge. Experiments indicate that proposed framework effectively performs annotation task and exhibits strong scalability. Its structured outputs provide actionable benefits for students, teachers, OJS, and downstream educational applications.

\bibliography{aaai2027}


\end{document}